\documentclass[runningheads]{llncs}

\usepackage{booktabs}
\usepackage{subcaption}
\usepackage{xcolor}  
\usepackage[hyphens]{url}
\usepackage{hyperref}
\hypersetup{breaklinks=true}
\usepackage{float} 

\usepackage[T1]{fontenc}

\usepackage{graphicx}

\usepackage{eso-pic}

\AddToShipoutPictureFG*{%
  \AtPageUpperLeft{%
    \put(0,-65){%
      \makebox[\paperwidth][c]{%
        \parbox{13cm}{%
          \centering\normalfont\fontsize{11}{13}\selectfont
          Published in Document Analysis and Recognition --
          ICDAR 2025 Workshops,\\
          LNCS, vol.~16226, Springer, 2026, pp.~194--210.\\
          DOI: 10.1007/978-3-032-09371-4\_12
        }%
      }%
    }%
  }%
}

\begin{document}

\title{Modular OCR Using Web Scraping Data}

\titlerunning{Modular OCR Using Web Scraping Data}



\author{Guy Gisfan\inst{1}\orcidID{0009-0000-9119-9331} \and
Eli O. David\inst{1}\orcidID{0000-0003-2904-4982} \and
Nathan S. Netanyahu\inst{1,2}\orcidID{0000-0001-6648-9441}}

\authorrunning{G. Gisfan et al.}

\institute{Bar-Ilan University, Ramat Gan 5290002, Israel \and
College of Law and Business, Ramat Gan 5257346, Israel}

\maketitle       

\begin{abstract}
This paper explores the effectiveness of traditional (modular) Optical Character Recognition (OCR) pipelines compared to Large Vision Language Models (LVLMs), particularly in terms of robustness, accuracy, and resource efficiency. We propose leveraging web-generated datasets to train OCR systems, highlighting the rich diversity of layouts, styles, and linguistic variations offered by web content. Our approach shows that web scraping with smart augmentations can generate diverse OCR training datasets for training modular OCR. Acquiring website screenshots for modular OCR training has yet to be explored and requires precise word localization for training the word detection model. This differs from many LVLMs, which are mostly trained end-to-end to extract full text.
Experimental evaluations demonstrate that even though we trained our OCR pipeline on design website templates for developers rather than real public websites, we achieved competitive and even superior results with the state-of-the-art LVLM-based models and superior results in noisy and distorted scenarios, while requiring fewer computational resources for training and inference. These findings underscore the long-lasting relevance of modular OCR systems in diverse and resource-constrained settings. Although LVLMs present advantages in handling diverse and generalized tasks, their use is unnecessary for the OCR task, where modular pipelines excel in terms of efficiency and performance.

\end{abstract}

\section{Introduction}
Optical Character Recognition (OCR) plays a critical role in digitizing and extracting textual information from images. While Large Vision Language Models (LVLMs) have garnered attention for their end-to-end capabilities, modular OCR pipelines—comprising modular components for segmentation, recognition, and post-processing—continue to offer significant advantages, particularly in resource-constrained settings. One key factor that influences OCR performance is the choice of training data, which directly affects the model's adaptability and robustness to real-world challenges.

Developing an OCR system requires a lot of training data in order to achieve good results. Several solutions have been proposed to synthetically create this amount of data. For example, PDF-derived datasets proposed in~\cite{ddi,got,fox}. However, PDFs tend to be with structured layout, potentially limiting their utility for training models that need to perform well on unstructured or noisy inputs. In addition, PDFs mostly contain formal linguistic text and therefore do not present a good coverage of linguistic variations such as slang. 

In contrast, the World Wide Web (WWW) is known for its diversity of styles, decorations, text layouts, and linguistic variations. We believe that using website screenshots as OCR data for training can yield a layout-diverse dataset. Together with image augmentations, one can create a dataset that is sufficiently challenging and covers many real-world scenarios. 

Previous studies on web-based data for OCR training have primarily utilized LVLMs as end-to-end OCR solutions. To the best of our knowledge, we are the first to train a modular OCR system using website data, which introduces additional technical challenges. In this paper, we present a detailed study on optimizing the accuracy of web-generated data—an essential aspect for modular OCR training—addressing gaps in previous research. 

Recent models (e.g., ~\cite{Llama}) are trained on several undisclosed public or proprietary datasets, making it unclear how readily they can be adapted to new target languages in a fully automated manner. In contrast, our approach only requires scraping websites in the target language, greatly simplifying multilingual adaptation while retaining the advantages of compact modular models. By comparison, models trained on PDF-based datasets are typically limited by low linguistic and visual diversity.

Additionally, we introduce our online augmentation technique, which allows augmenting web pages. For example, it enables modifying fonts to specific styles (e.g., handwritten fonts) or adjusting text content to match a target linguistic distribution, allowing our method to automatically extend to new domains and still preserve rich layout design. This method allows training an OCR pipeline on website templates rather than real public websites, offering automatic usage of open-source HTML templates that consist of rich layout diversity with rich content. This approach empowers any user to develop their own OCR engine without concerns about copyright issues or the cyber security risks associated with automatically crawling websites.

An advantage of traditional OCR pipelines lies in their smaller number of parameters compared to LVLMs. In addition, LVLMs prioritize reasoning and sacrifice the efficient encoding of dense textual data~\cite{got}. Finally, although LVLMs aim to provide an end-to-end solution that simplifies the OCR pipeline, most of them still require separate training phases~\cite{got}—some of which are dedicated to individual modules.

In this study, we demonstrate that traditional OCR pipelines trained on web-scraped datasets outperform state-of-the-art end-to-end LVLMs with OCR capabilities, particularly under noisy conditions and across two distinct domains. Our findings emphasize the importance of leveraging diverse training data that can be easily extended to other languages automatically and highlight the enduring relevance of modular OCR architectures in an era dominated by large-scale end-to-end models. 

Our main contributions are as follows:
\begin{enumerate}
    \item We are the first to study web-based OCR data generation for modular OCR, tackling its unique challenges and providing a detailed explanation of the process. We expect to be also the first to publicly release the data generation code together with the datasets and models.\footnote{https://github.com/guy-g/Modular-OCR-Using-Web-Scraping-Data}
    \item We present a loss-masking technique for detection training that handles uncertain regions in website screenshots by preventing backpropagation errors in areas with unreliable text labels, including embedded images in web pages with unparsable text.
    \item We introduce an online augmentation technique, which allows modifying website fonts, styles, and text content to match a desired linguistic distribution, improving the diversity and realism of the training data.
    \item Experimental results show that our modular OCR pipeline achieves competitive performance with state-of-the-art LVLM-based OCR models and outperforms LVLMs in noisy and distorted environments, while requiring significantly fewer computational resources for both training and inference.
\end{enumerate}

\section{Related Work and Its Limitations}
Many previous works on synthetic data generation for modular OCR pipelines focus on either the detection module or the recognition module, with few proposing a unified approach that encompasses the entire OCR pipeline. Most synthetic OCR datasets target only the recognition component—often referred to as the OCR module itself—by generating word-level or line-level data~\cite{style_transfer_recognition,synthetic_recipe,handwritten_text_google,indic_data,efficient_lexicon_free,belval,synth_tiger}. Other approaches that focus on word or line detection~\cite{border_learning,automated_ocr,ddi} often fail to generalize across languages or to more complex domains. To the best of our knowledge, we are the first to train a modular OCR system using web-based data.

The development of OCR systems has seen significant advancements through various methodologies, including the use of web-crawled datasets and the introduction of advanced end-to-end models. In the following, we examine two closely related areas: (1) OCR using web-crawled data, and (2) current LVLM approaches for OCR.

\subsection{Web-Crawling Based OCR}

Recent works have explored leveraging web-crawled datasets to train OCR as
an LVLM task. However, existing approaches suffer from several limitations. First, previous works did not release their models~\cite{amazon}, their data generation code~\cite{pix2struct,amazon,Llama}, or datasets~\cite{pix2struct,amazon,Llama}, limiting reproducibility and independent validation of their results.

Additionally, our paper is the first to apply web-generated data for training a modular OCR pipeline. Acquiring web-based data for OCR training differs between modular OCR and LVLMs. Most LVLMs trained on such data only require the extracted text from screenshots, without needing precise word localization, as they are trained in an end-to-end manner. In contrast, a modular OCR system, which includes a detection or segmentation model, demands more fine-grained data.

Lee et al. developed Pix2Struct~\cite{pix2struct} to extract bounding boxes for each element within a Document Object Model (DOM). However, since these boxes often contain multiple words (e.g., paragraphs), Pix2Struct does not extract word-level bounding boxes. Following Pix2Struct, Dubey et al. have introduced Llama 3.2~\cite{Llama} for their data generation method.

Gao et al.~\cite{amazon} successfully extracted word-level bounding boxes, but did not report how accurately these boxes were generated. For instance, using \textit{getBoundingClientRect} yields bounding boxes that may include padding around text elements. However, the exact padding to subtract may not be clearly determined in certain scenarios. Since tight bounding polygons are essential for training word segmentation models, we propose a computer vision-based method to refine these boxes—ensuring accurate, tightly fitted boundaries, which is especially important in dense-text settings.

\begin{figure}[h]
    \centering
    \includegraphics[width=0.49\textwidth]{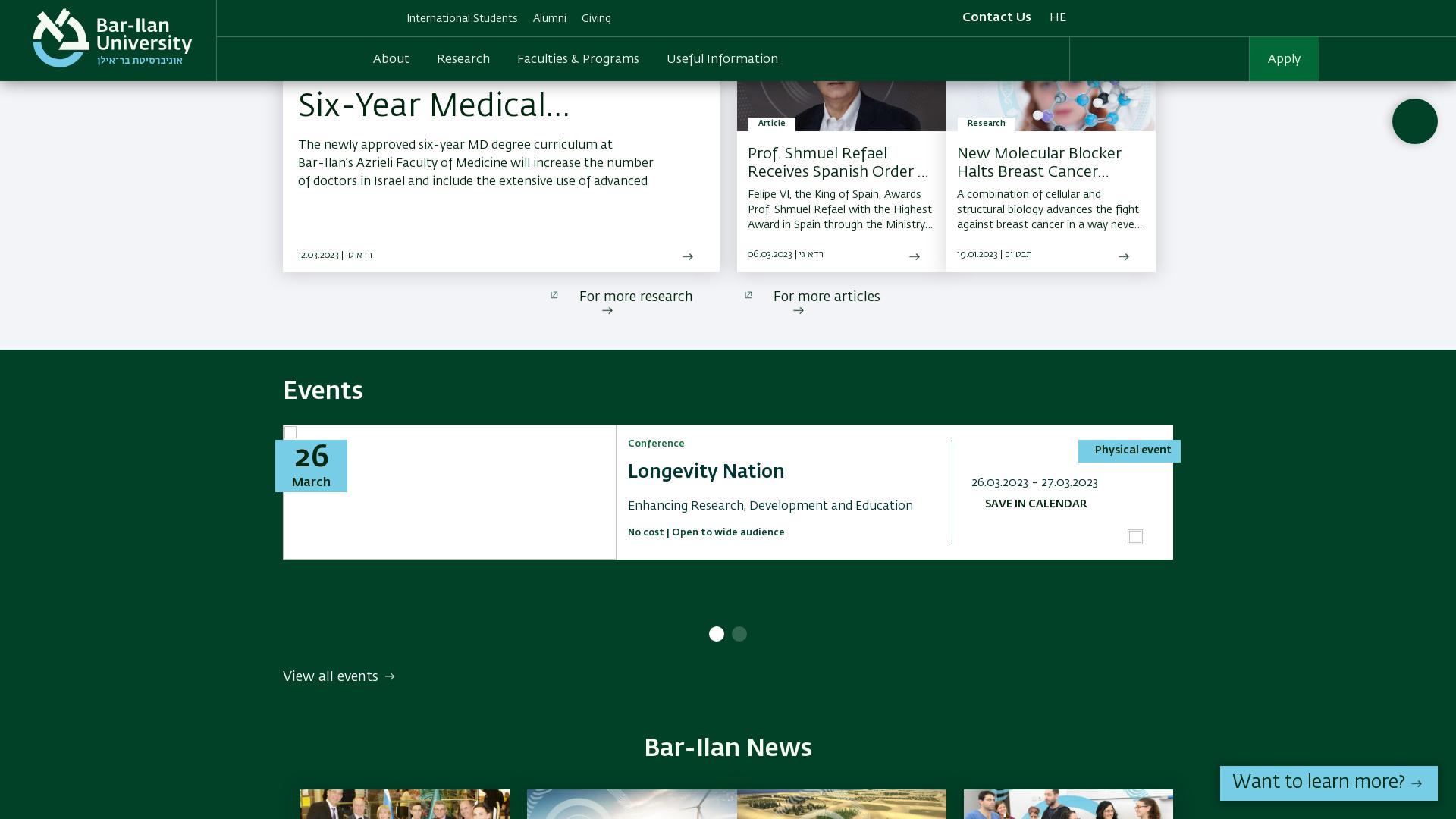}
    \centering
    \includegraphics[width=0.49\textwidth]{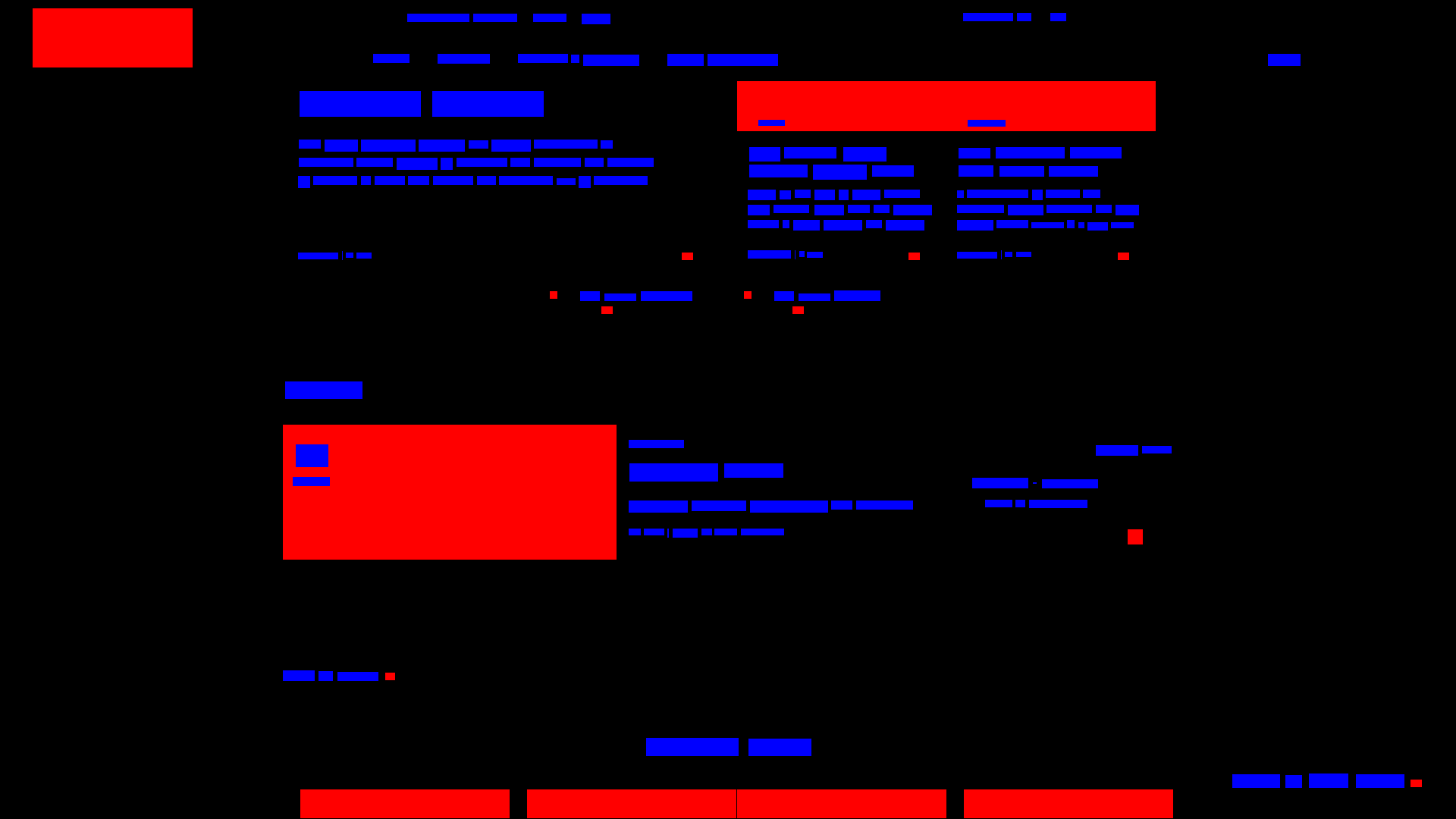}
    \caption{Screenshot of a web page and its corresponding annotations. {\color{blue}Blue} regions indicate word instances, while {\color{red}red} regions highlight image areas. Note the logo in the top-left corner, which contains text that cannot be parsed—except by applying an external OCR engine. We address this here by masking image regions during loss computation, offering a practical solution.}
    \label{fig:mask_example}
\end{figure}

Handling embedded images in web pages poses an additional challenge. Because such images may contain text that cannot be parsed, training a word segmentation model on them is not straightforward. Prior works~\cite{pix2struct,amazon,Llama} have largely overlooked this issue or focused instead on reconstructing the HTML tree, which fails to capture text embedded within images and thus cannot extract full textual content from web page screenshots. In this study, we mitigate the problem by masking image regions during loss computation, thereby avoiding backpropagation errors from areas that may lack ground-truth labels. Fig.~\ref{fig:mask_example} illustrates an example of words and images extracted from a given web-page.

In contrast to these previous approaches, we introduce \textit{online augmentations} to artificially bridge the gap between website content and the target domain. For example, we enable on-the-fly modifications of fonts, styles, and text content on web pages to better match the target distribution before extracting OCR data. Not only does this approach help mitigate minor domain gaps, but it also allows us to bypass the use of real websites by leveraging open-source templates—demonstrating the strength of our method while avoiding copyright concerns.

Additionally, the above methods generate millions of screenshots (e.g., to address distribution shifts~\cite{amazon}). This requires intensive computational resources, making both data generation and training highly impractical. In contrast, our study demonstrates that training on smaller, well-curated datasets can be comparably effective, offering a more efficient alternative to the data-heavy requirements of LVLMs.

\subsection{Current LVLMs for OCR}
LLaVA-NeXT~\cite{Llava_next} demonstrated improved visual reasoning and OCR capabilities compared to its predecessor. It was trained using the DocVQA dataset, which is manually labeled, and the SynDog-EN dataset, a synthetic corpus of 500K images with corresponding OCR labels. Notably, neither dataset includes web-based content.

LLaMA 3.2 Vision 11B~\cite{Llama} is a multimodal large language model that combines image and text understanding. It extends the text-only LLaMA 3.1 by incorporating a separately trained vision adapter with cross-attention layers, allowing integration of image encoder outputs into the language model. For OCR training, the authors leveraged a proprietary OCR engine, though the training data for this engine remains undisclosed. Pretraining required 147,000 H100 GPU hours and 6 billion image-text pairs.

DocOwl 1.5~\cite{doc_owl} is a Visual Document Understanding (VDU) model designed to capture structural information in text-heavy images such as documents, tables, charts, and web pages.

General OCR Theory (GOT)~\cite{got}, in contrast to large LVLMs, uses significantly fewer parameters. It was trained on PDF documents and achieved state-of-the-art performance on the Fox benchmark~\cite{fox}. However, PDFs often lack diversity in fonts, colors, and layout styles, which limits the model's generalizability to visually richer domains.

\section{Methodology}
\subsection{Training Data}
\subsubsection{Data Generation Engine via Web-Scraping}
OCR data is generated by capturing screenshots of web pages and associating each image with tightly fitting word-level polygons paired with their corresponding text content. This data is used to train our OCR pipeline, which consists of a detection (or segmentation) model for extracting word polygons, a recognition model for transcribing the text within each polygon, and optionally a script identification model to route each word to the appropriate recognizer in multilingual setups.

 Given a URL, the web page is loaded using Selenium with a fixed window size, followed by random scrolling to introduce visual diversity in the captured screenshots. The subsequent extraction of word and image bounding boxes proceeds as follows:

\begin{enumerate}
\item Extract each word's bounding box by making each word as a separate element in the DOM tree.
\item Remove hidden text to eliminate false positives and ensure accurate labeling.
\item Replace pseudo-elements with empty elements to avoid missing word labels, since accessing pseudo-elements via standard JavaScript DOM methods is non-trivial. This helps prevent false negatives during word extraction.
\item Disable word breaks that could produce bounding boxes spanning entire lines.
\item Hide partially visible words in the viewport by making them transparent, ensuring that words that appear at scrolling boundaries are not included in the dataset.
\item Sample five points within each word's area in order to verify full visibility. If any of these points are obstructed, e.g., partially covered by another element, the engine excludes the word by making it transparent.
\item Hide all 'iframe' elements, as the DOM trees of embedded external websites are not accessible from the host document.
\item Conceal open shadow-root elements, as they can complicate text extraction.
\item Enforce a fixed reading direction to maintain consistency in text orientation.
\item Replace input element text attributes with empty strings, as shown in Fig.~\ref{fig:input_change}. In input elements such as text fields, text is typically stored in attributes like placeholder, value, or src. Because these attributes are not standard text nodes, splitting the text into individual words is non-trivial.

\begin{figure}[h]
    \centering
    \includegraphics[width=1.0\textwidth]{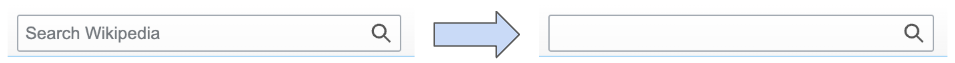}
    \caption{Modifying text placeholders in form elements, as extracting the location of each word is non-trivial.}
    \label{fig:input_change}
\end{figure}

\item Remove all 'alt' attributes from images, Scalable Vector Graphics (SVGs), videos, embedded elements, and elements with background images, as these often contain alternative text meant to describe content when the image is unavailable. This helps avoiding mislabeled text instances.
\item Extract image locations, since some images may contain embedded text that could lead to false negatives. Identifying these regions enables replacement with known non-text images or masking them during training to avoid backpropagation through those areas.
\item Remove images that are partially outside the viewport or overlapping its boundaries to maintain dataset consistency.
\item Capture a screenshot of the web page.
\item Detect and remove word-level padding. Unlike borders and margins, padding is more difficult to compute accurately using JavaScript. To ensure tight word bounding boxes, the engine captures two sub-screenshots per word, i.e., one with visible text and another with the text rendered transparent. By comparing them pixel by pixel, it generates a precise binary mask and refines the bounding box to match the true word extent.
\item Capture a secondary screenshot and compare it with the original. If major visual differences are detected—such as pop-ups, login prompts, advertisements, animations, or live-updating banners, the sample is discarded to ensure the extracted text remains static and reliable.
\item Merge adjacent bounding boxes along the $x$-axis whenever there is no gap between them, treating them as a single word, since web designers sometimes split a single word across multiple HTML tags.
\end{enumerate}

\subsubsection{Complementary Data Generation Engine for Recognition Model}
\begin{figure}[h]
    \centering
    \includegraphics[width=0.5\textwidth]{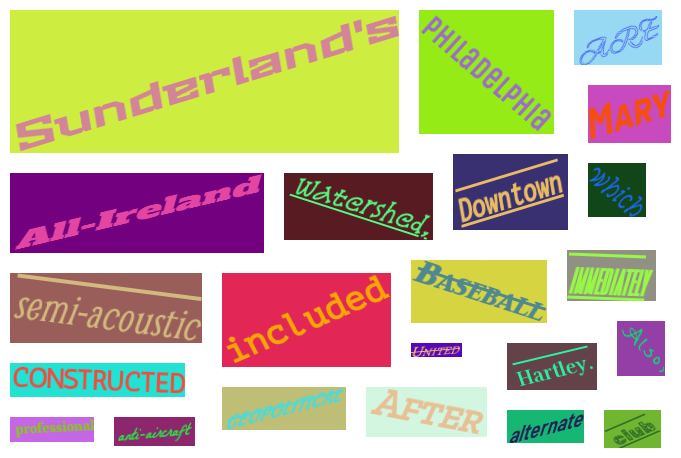}
    \caption{Examples of synthetic word images generated by the complementary engine, rendered with random fonts, colors, writing styles, rotations, and padding from the margins.}
    \label{fig:examples_data_V2}
\end{figure}

Following prior works~\cite{style_transfer_recognition,synthetic_recipe,handwritten_text_google,belval,synth_tiger}, we developed a complementary data generation engine that produces word-level images, in addition to the dataset created by the web-crawling-based engine. Since this engine outputs isolated word images, it is intended solely for training the recognition model (and optionally a script identification model), but is not applicable for training the detection model. Each word is rendered from a given dictionary using randomly sampled font, size, style, text color, background color, and rotation. Additional styles—such as italic, bold, or underline—are also applied at random. Finally, to improve robustness against detection errors~\cite{synth_tiger}, random padding is added around the word in each direction. Examples of the generated word images are shown in Fig.~\ref{fig:examples_data_V2}.

\subsubsection{Data Augmentation}
To reduce the domain gap between web-generated data and real-world OCR scenarios, such as scanned documents (often affected by geometric distortions and motion blur) or handwritten text, we introduce two forms of augmentation, i.e., online augmentations, 
which alter website content prior to screenshot capture, and offline augmentations, which apply transformations directly to the resulting images.

\begin{figure}[h]
    \centering
\begin{subfigure}[t]{0.49\textwidth}
    \centering
    \includegraphics[width=\textwidth]{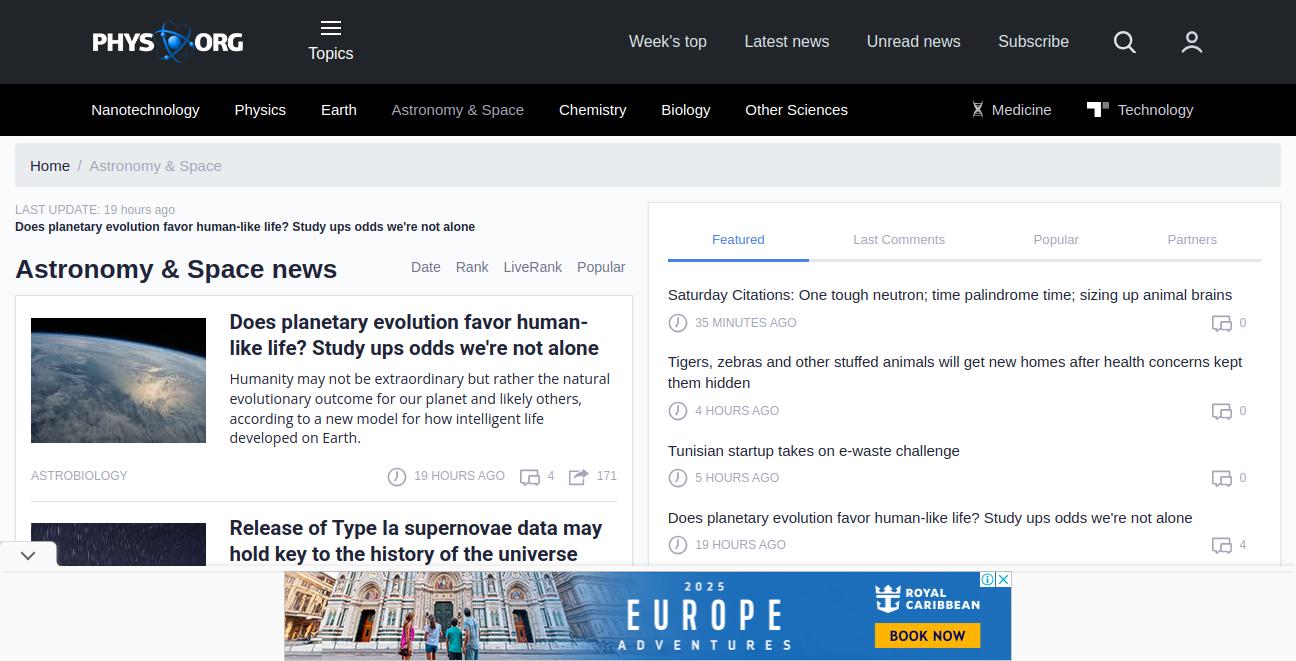}
    \caption{Original web page}
\end{subfigure}
\hfill
\begin{subfigure}[t]{0.49\textwidth}
    \centering
    \includegraphics[width=\textwidth]{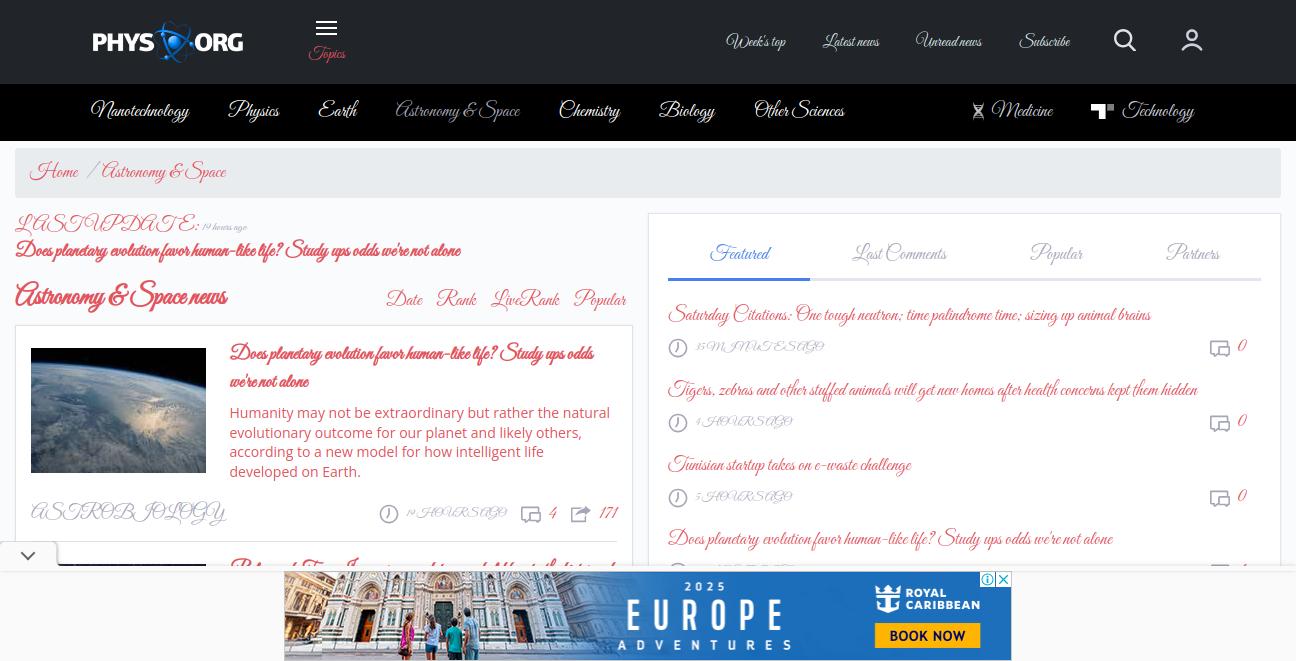}
    \caption{Web page after applying online augmentations. A handwritten font was utilized along with a change in color.}
\end{subfigure}
    \caption{Web page before and after online augmentations. Source:~\cite{phys_org}}
    \label{fig:webpage_before_and_after}
\end{figure}

\begin{figure}[h]
    \centering
    \includegraphics[width=0.7\textwidth]{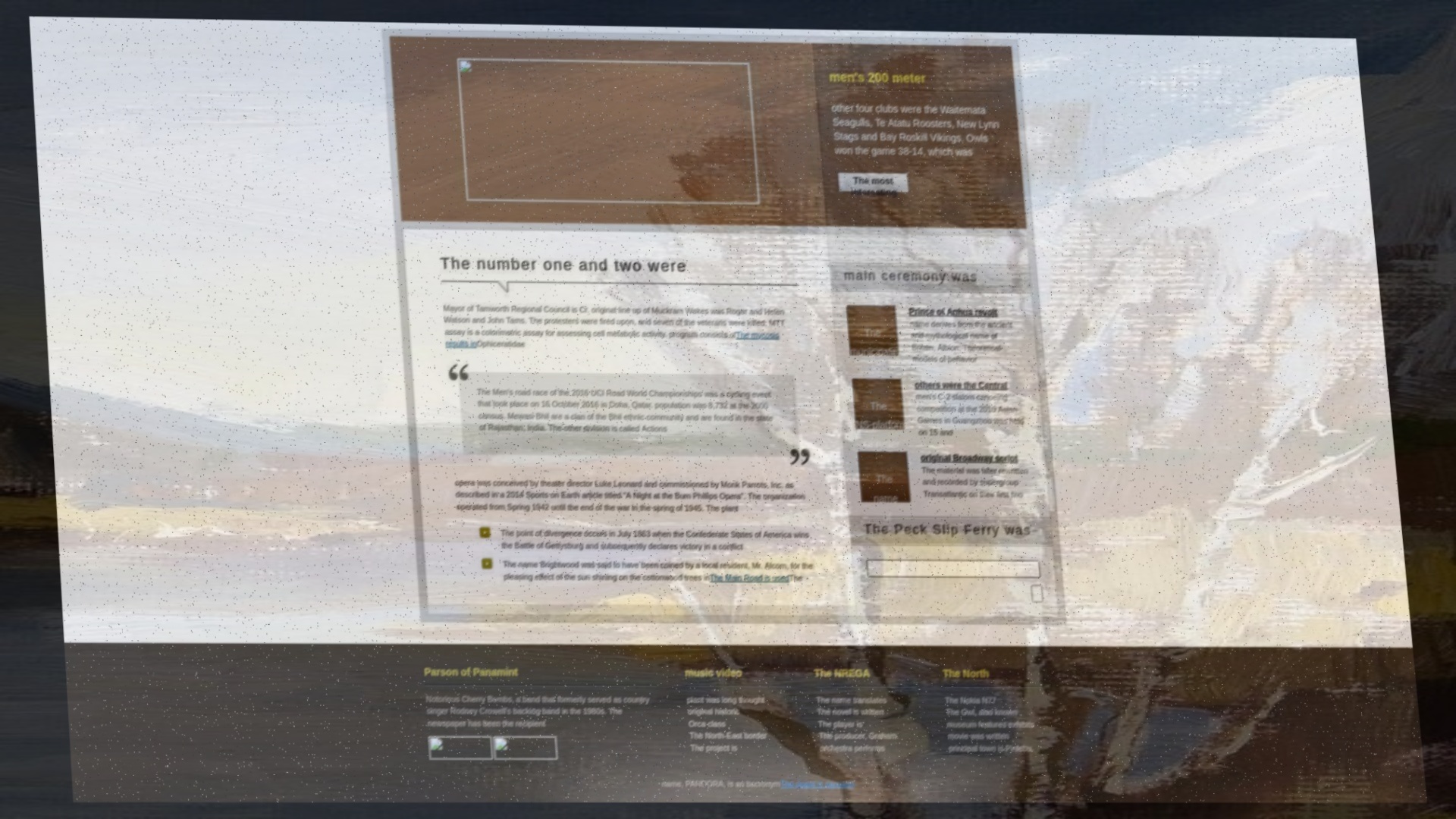}
    \caption{An example combining online augmentations (modifying website content) with offline augmentations (perspective transformation, background image blending, and additive noise).}
    \label{fig:aug_1}
\end{figure}

\begin{enumerate}
\item \textbf{Online data augmentations}: Refer to modifications applied directly to a website's content before capturing a screenshot. For example, the font across a web page can be replaced with a handwritten-style font, allowing the generation of handwritten-style OCR data while preserving the web page’s rich layout and textual structure.
We propose further classifying online augmentations into two sub-categories: (i) Global online augmentations, i.e., modifications applied uniformly across the entire web page, such as changes to font, text color, text size, or letter spacing, and (ii) local online augmentations, i.e., modifications applied independently to each text element (e.g., paragraphs), where attributes like font or color are varied on a per-instance basis. An example of a web page before and after applying online augmentations is shown in Fig.~\ref{fig:webpage_before_and_after}.

\item \textbf{Offline data augmentations}: Refer to transformations applied at the image level after capturing a screenshot of the website along with its associated labels. We further categorize offline augmentations into six types: (i) Convolutional filter–based augmentations, including Gaussian blur, motion blur, Sophia filter, and pencil-style rendering, (ii) additive noise, e.g., Laplacian, salt-and-pepper, and Gaussian noise, (iii) color augmentations such as solarization, posterization, and color inversion. (iv) compression artifacts, e.g., JPEG compression, (v) background blending via alpha composition with background image, and (vi) geometric distortions, including perspective transformation, elastic distortion~\cite{elastic} which mimics wave-like handwritten text, and aspect ratio distortion. (Note that geometric distortions require adjusting both the binary masks and the bounding box labels accordingly.) An example of a combination of online and offline augmentations is shown in Fig.~\ref{fig:aug_1}.
\end{enumerate}

\subsection{Models}

We intentionally selected well-established and simple model architectures for both the detection and recognition models. For instance, our detection model is based on the classic U-Net architecture~\cite{unet} — simpler than more recent alternatives like CRAFT~\cite{craft} used in EasyOCR~\cite{easyocr}. This was a deliberate choice, aiming to highlight the strength and quality of our data rather than relying on advanced model designs.

\subsubsection{Word Detection Model}
Given that segmentation-based detection models are well suited for OCR tasks, we adopt the U-Net architecture~\cite{unet}, using the implementation provided in~\cite{unet_based_model}, followed by a connected components analysis to extract word polygons.
To address the class imbalance between text and background pixels, we follow~\cite{east,uht_net} and apply class-balanced cross-entropy during training.

In addition, we apply image masking during loss computation to handle text instances that cannot be extracted from web page images. Specifically, the Negative Log-Likelihood (NLL) loss is multiplied by a binary mask that essentially excludes gradients in regions containing images from contributing to the training signal. Thus, our segmentation loss function is given by:
\begin{equation}
    L = \sum_{i,j} [I_{mask} \odot (-w_{bg} \log(\frac{{\hat{I}}_{bg}}{{\hat{I}}_{bg} + {\hat{I}}_{text}}) \odot I_{bg} - w_{text}  \log(\frac{{\hat{I}}_{text}}{{\hat{I}}_{bg} + {\hat{I}}_{text}}) \odot I_{text})]_{i,j}
\end{equation}
where \(\odot\) indicates element-wise multiplication, \(I_{mask}\) is the binary mask of images that appears in the screenshot, \(I_{bg}\) and \(I_{text}\) are the ground-truth binary masks of background and text pixels respectively, \(\hat{I}_{bg}\) and \(\hat{I}_{text}\) are the predicted segmentations of background and text pixels respectively, \(w_{bg}\) and \(w_{text}\) are the inverted frequencies of background pixels and word pixels, respectively, and \((i, j)\) denote all the pixel coordinates. 

\subsubsection{Word Recognition Model}
The input image to the recognition model is resized to 
$48 \times 150$ pixels while preserving its aspect ratio, with padding added when necessary. For feature extraction, we use a ResNet backbone as described in~\cite{what_is_wrong_with_str_comparison}, followed by a Transformer Encoder~\cite{attention_is_all_you_need} for sequence modeling. The encoder consists of four layers, each with 16 self-attention heads and a hidden size of 512. A fully-connected layer is applied at the final stage for character prediction. The model is trained using the NLL loss function.

\subsubsection{Layout Prediction}
We utilize the Tesseract~\cite{Tesseract} heuristic-based layout analysis, which includes paragraph detection with reading order to accurately group and sequence words according to their correct reading order.

\section{Experiments}
We generated OCR training data by crawling web templates designed for developer use. This approach avoids copyright issues commonly associated with real websites and reduces the risk of malware during automated web crawling, while also demonstrating the effectiveness of our online augmentation strategy. By modifying the content of these templates (e.g., replacing text) prior to screenshot capture, we produced diverse and flexible OCR training samples. Additionally, we included Wikipedia pages to further expand the dataset. Two distinct datasets were constructed—one per data generation engine—with random offline augmentations applied to both. Specifically, Type I was generated via web scraping and template-based augmentation, while Type II was produced using the complementary engine that renders synthetic word images for recognition.

For the Type I dataset, we automated the download of all freely available web templates from TemplateMO~\cite{templatemo} and Free-CSS~\cite{free_css}. Table~\ref{table:resources_web_pages_type_I} summarizes the number of web templates and individual web pages obtained from each source. As part of the online augmentation process, we replaced the original template text with content from the Wikipedia Sentences corpus~\cite{wiki_sentences} and with synthetic text generated using the 'faker' Python package. Additionally, template fonts were substituted with a diverse set of 3,353 fonts licensed under the SIL Open Font License (OFL), sourced from Google Fonts~\cite{google_fonts}.

For offline augmentations, we enriched the screenshots by overlaying background images sourced from the Describable Textures Dataset (DTD)~\cite{dtd}, which contains 5,640 texture images with a wide variety of patterns. It is important that background images do not contain any text, as unlabeled text instances would compromise the accuracy of the synthetic dataset. The use of a texture dataset is advantageous, as textures rarely include text while offering high visual diversity. Nonetheless, we manually excluded 14 images that were found to contain explicit text.

\begin{table}[!htbp]
\centering
\caption{Number of web pages downloaded per resource.}
\begin{tabular}{||l||c||}
\hline
\hline
\multicolumn{1}{||c||}{Source} &  \multicolumn{1}{c||}{\#Web pages} \\
\midrule
    TemplateMO (templates) & 598 \\
    Free-CSS (templates) & 3,047 \\
    Wikipedia & 7,737 \\
    \textbf{Total} & \textbf{11,382} \\
\hline
\hline
\end{tabular}
\label{table:resources_web_pages_type_I}
\end{table}

For the Type II dataset, words are sampled with a 70\% probability from the Wikipedia Sentences corpus~\cite{wiki_sentences}, and with a 30\% probability from randomly generated dates, strings, and words produced using the 'faker' Python package. Fonts are randomly selected from the collection of 3,353 fonts in Google Fonts~\cite{google_fonts}.

The number of samples generated for detection and recognition training is summarized in Tables~\ref{table:v1_dataset_size} and~\ref{table:v2_dataset_size}, respectively.
For detection, the model was trained using a crop size of 320 pixels and the Adam optimizer. Training was performed for 300 epochs with a linear learning rate scheduler, starting from an initial learning rate of 1E-4.
For the recognition model, we also used the Adam optimizer with a fixed learning rate of 1E-4, training for 221 epochs.

\begin{table*}[!htbp]
\centering
\caption{Number of samples for detection; augmented samples refer to image samples modified using offline image augmentation.}
\begin{tabular}{||l||ccc||ccc||}
\hline
\hline
\multicolumn{1}{||c||}{Dataset} &  \multicolumn{3}{c||}{Train} & \multicolumn{3}{c||}{Validation} \\
\midrule
{}   & Clean & Augmented & Total & Clean & Augmented & Total \\
\midrule
Type I   &  23,943 & 23,794 & \textbf{47,737} & 5,944 & 6,093 & \textbf{12,037} \\
\hline
\hline
\end{tabular}
\label{table:v1_dataset_size}
\end{table*}

\begin{table*}[!htbp]
\centering
\caption{Number of samples for recognition; Augmented samples refer to image samples modified using offline image augmentation.}
\begin{tabular}{||l||ccc||ccc||}
\hline
\hline
\multicolumn{1}{||c||}{Dataset} &  \multicolumn{3}{c||}{Train} & \multicolumn{3}{c||}{Validation} \\
\midrule
{}   & Clean & Augmented & Total & Clean & Augmented & Total \\
\midrule
Type I   &  5,658,408 & 5,652,631 & \textbf{11,311,039} & 1,445,525 & 1,466,023 & \textbf{2,911,548} \\
Type II   &  983,999 & 983,999 & \textbf{1,967,998} & 245,998 & 245,998 & \textbf{491,996} \\
\hline
\hline
\end{tabular}
\label{table:v2_dataset_size}
\end{table*}

\section{Evaluations}
We evaluated our model using the Fox dataset~\cite{fox}, which contains images of simple PDF pages. To assess cross-domain performance, we also included an equally sized collection from the Silatus project~\cite{silatus}, comprising screenshots of English web pages with diverse layouts. Notably, the Silatus labels contain the entire web page text, not just the visible content in the screenshots, so we expect there a lower recall. The Fox dataset is considered an Out of Distribution (OOD) benchmark for our model, as we trained solely on web pages and not on PDF pages, in contrast to other models (that were even trained on Fox's own training split). Nevertheless, we find that the diversity of web pages enables our model to achieve competitive and, in some cases, superior performance on the Fox dataset—particularly under distortion—and higher recall and F1 scores on the Silatus dataset in both clean and distorted settings.

We compare our model with state-of-the-art LVLMs used for OCR tasks and for which publicly available models are released. Additionally, we evaluate its performance against two widely used open-source OCR engines, i.e., EasyOCR~\cite{easyocr} and Tesseract~\cite{Tesseract}, to benchmark it against popular modular OCR systems.

Table~\ref{table:clean_eval} presents the results on the original (clean) datasets. While GOT achieves slightly better performance on the Fox dataset—with a 1.41\% higher recall, which is expected since it was trained on the training split of this dataset—it underperforms on the more complex Silatus dataset, where our model outperforms it by 5.73\%. This suggests that GOT may be overfitted to domains with simpler PDF structures. Overall, our model achieves the highest average recall and F1 scores.

\begin{table*}[!htbp]
\begin{center}
\caption{Recall, precision, and F1 on Fox and Silatus datasets; bold and underline values denote best and second best results, respectively.}
\resizebox{\textwidth}{!}{
\begin{tabular}{||l||ccc||ccc||ccc||}
\hline
\hline
\multicolumn{1}{||c||}{Model (\#Parameters)} & \multicolumn{3}{c||}{Fox} & \multicolumn{3}{c||}{Silatus} & \multicolumn{3}{c||}{Average} \\
\midrule
{} & Recall & Precision & F1 & Recall & Precision & F1 & Recall & Precision & F1 \\
\midrule
EasyOCR (24M) & 75.27 & 79.22 & 77.17 & \underline{26.17} & \underline{78.88} & \underline{33.95} & 50.72 & 79.05 & 55.56 \\
Tesseract (unknown) & 94.8 & 95.39 & 95.09 & 24.75 & \textbf{79.19} & 32.16 & 59.77 & \textbf{87.29} & \underline{63.62} \\
DocOwl 1.5 (8.1B) & 47.07 & 63.82 & 47.41 & 15.22 & 55.7 & 19.2 & 31.14 & 59.76 & 33.3 \\
Llama 3.2 (11B) & 91.47 & 91.65 & 90.18 & 24.02 & 62.3 & 28.16 & 57.75 & 76.97 & 59.17 \\
Llava 1.6 (7B) & 31.17 & 18.27 & 18.35 & 19.81 & 48.37 & 22.65 & 25.49 & 33.32 & 20.50 \\
GOT (570M) & \textbf{97.47} & \textbf{97.04} & \textbf{97.18} & 22.84 & 71.02 & 28.1 & \underline{60.15} & 84.03 & 62.64 \\
Ours (77M) & \underline{96.06} & \underline{96.23} & \underline{96.14} & \textbf{28.57} & 72.27 & \textbf{34.89} & \textbf{62.32} & \underline{84.25} & \textbf{65.52} \\
\hline
\hline
\end{tabular}
}
\label{table:clean_eval}
\end{center}
\end{table*}

To rigorously evaluate the robustness of our model under noisy conditions, we employed a distinct augmentation framework during testing. This framework is used for new noise types that are not introduced during training or with other parameter configurations and with different composition orders, ensuring a clear separation from the augmentations used during training. This setup provides a more accurate assessment of the generalization and robustness of the model to unseen distortions.

\begin{figure}[!htbp]
    \centering
    \begin{subfigure}[t]{0.49\textwidth}
        \centering
        \includegraphics[width=\textwidth]{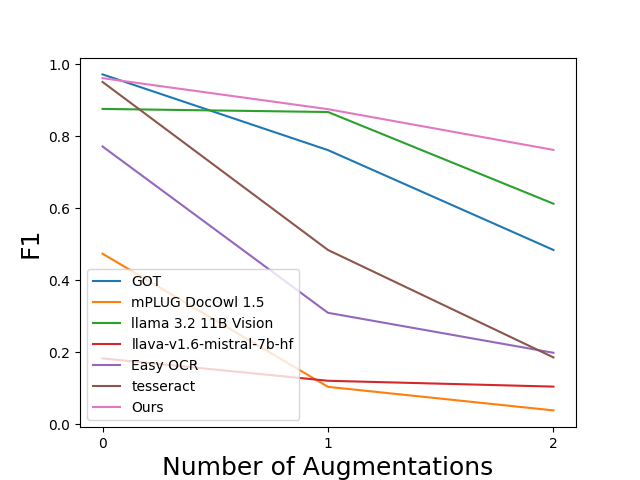}
        \caption{Geometric augmentations}
        \label{fig:f1_fox_geometric}
    \end{subfigure}
    \label{fig:f1_fox}
    \hfill
    \begin{subfigure}[t]{0.49\textwidth}
        \centering
        \includegraphics[width=\textwidth]{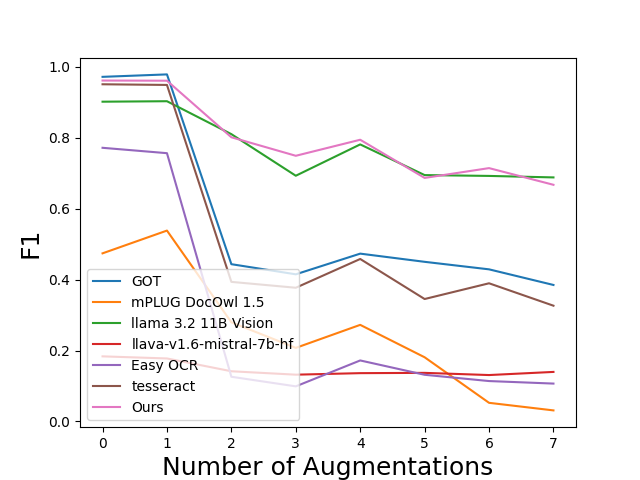}
        \caption{Additive \& filter-based augmentations}
        \label{fig:f1_fox_additive_or_filter}
    \end{subfigure}
    \caption{F1 score as a function of number of augmentations on Fox dataset.}   
\end{figure}

\begin{figure}[!h]
    \centering
    \begin{subfigure}[t]{0.49\textwidth}
        \centering
        \includegraphics[width=\textwidth]{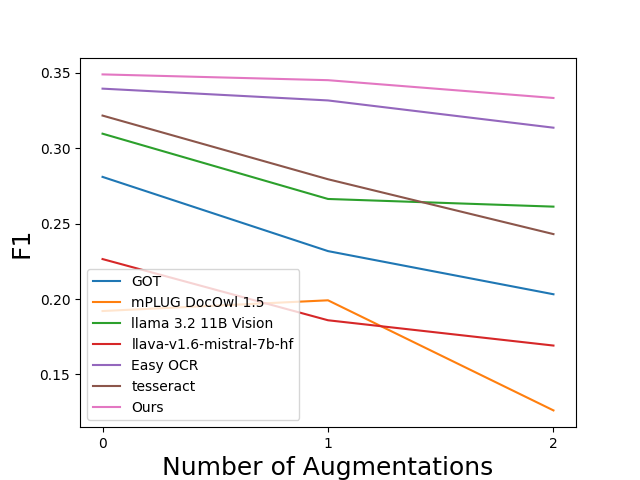}
        \caption{Geometric augmentations}
        \label{fig:f1_silatus_geometric}
    \end{subfigure}
    \label{fig:f1_silatus}
    \hfill
    \begin{subfigure}[t]{0.49\textwidth}
        \centering
        \includegraphics[width=\textwidth]{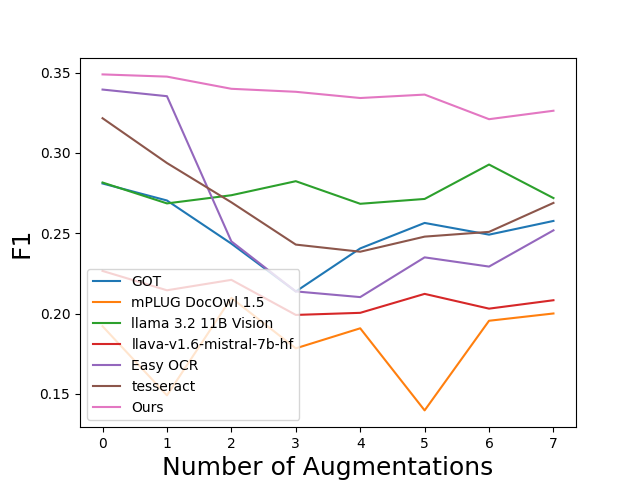}
        \caption{Additive \& filter-based augmentations}
        \label{fig:f1_silatus_additive_or_filter}
    \end{subfigure}
    \caption{F1 score as a function of number of augmentations on Silatus dataset.}
\end{figure}

We observe that as the number of augmentations increases, the performance of LVLMs degrades significantly faster than that of our model—particularly under noisy conditions—even on the Fox dataset.
Fig.~\ref{fig:f1_fox_geometric} (Fox dataset) and Fig.~\ref{fig:f1_silatus_geometric} (Silatus dataset) present F1 scores under geometric noise, demonstrating that our model consistently outperforms competing methods as the level of augmentation increases.
In a realistic evaluation scenario involving two geometric transformations (Table~\ref{table:geometric_2}), GOT experienced a 49.07\% drop in recall, DocOwl dropped by 43.67\%, and LLaMA by 23.05\%. In contrast, our model showed only a 21.1\% decrease on the Fox dataset, achieving the best performance overall. A similar trend is evident on the Silatus dataset; as shown in Table~\ref{table:geometric_2} and Fig.~\ref{fig:f1_silatus_geometric}, our model’s recall declined by just 1.57\%, yet still exceeded the clean-setting recall of all other models. This highlights the superior robustness of our model to geometric distortions across both datasets. Overall, our model consistently achieves the best results under geometric transformations on both benchmarks.

\begin{table*}[!htbp]
\caption{Recall, precision, and F1 on Fox and Silatus datasets with two geometric augmentations; bold and underline values denote best and second best results, respectively.}
\resizebox{\textwidth}{!}{
\begin{tabular}{||l||ccc||ccc||ccc||}
\hline
\hline
\multicolumn{1}{||c||}{Model (\#Parameters)} & \multicolumn{3}{c||}{Fox} & \multicolumn{3}{c||}{Silatus} & \multicolumn{3}{c||}{Average} \\
\midrule
{} & Recall & Precision & F1 & Recall & Precision & F1 & Recall & Precision & F1 \\
\midrule
EasyOCR (24M) & 18.78 & 21.59 & 19.9 & \underline{23.91} & \textbf{75.78} & \underline{31.36} & 21.34 & 48.68 & 25.63 \\
Tesseract (unknown) & 15.88 & 34.65 & 18.62 & 17.82 & 71.76 & 24.3 & 16.85 & 53.21 & 21.46 \\
DocOwl 1.5 (8.1B) & 3.4 & 24.05 & 3.91 & 10.52 & 45.89 & 12.61 & 6.96 & 34.97 & 8.26 \\
Llama 3.2 (11B) & \underline{68.42} & 62.65 & \underline{61.29} & 23.78 & 59.97 & 26.12 & \underline{46.1} & 61.31 & \underline{43.7} \\
Llava 1.6 (7B) & 19.57 & 14.21 & 10.51 & 15.25 & 39.72 & 16.91 & 17.41 & 26.97 & 13.71 \\
GOT (570M) & 48.4 & \underline{67.15} & 48.44 & 16.54 & 66.43 & 20.31 & 32.47 & \underline{66.79} & 34.38 \\
Ours (77M) & \textbf{74.96} & \textbf{79.45} & \textbf{76.22} & \textbf{27.00} & \underline{72.10} & \textbf{33.33} & \textbf{50.98} & \textbf{75.78} & \textbf{54.78} \\
\hline
\hline
\end{tabular}
}
\label{table:geometric_2}
\end{table*}
When evaluating the impact of multiple additive and filter-based noise augmentations, as shown in Fig.~\ref{fig:f1_fox_additive_or_filter} (Fox dataset) and Fig.~\ref{fig:f1_silatus_additive_or_filter} (Silatus dataset), we observe that as the number of augmentations increases, the performance gap between our model and competing models widens in most cases, demonstrating strong robustness to real-world noise conditions across both datasets. An exception is LLaMA 3.2 on the Fox dataset, which may have benefited from training on undisclosed data sources that potentially include the Fox training split. In the extreme setting of seven combined additive and filter-based noise augmentations, our model achieved either the best or second-best results on both datasets, closely competing with LLaMA 3.2 while using 142-fold fewer parameters. (See Table~\ref{table:additive_or_filter_7}.) Notably, widely used open-source modular OCR engines such as EasyOCR and Tesseract performed poorly under such heavy distortions, underscoring the need for improved data generation strategies—especially since our architecture and training procedures are based on commonly adopted practices. Finally, on the layout-diverse Silatus dataset, our model achieved the highest recall and F1 score, further confirming its robustness.

\begin{table*}[!htbp]
\begin{center}
\caption{Recall, precision, and F1 on Fox and Silatus datasets with seven additive and filter based augmentations; bold and underline values denote best and second best results, respectively.}
\resizebox{\textwidth}{!}{
\begin{tabular}{||l||ccc||ccc||ccc||}
\hline
\hline
\multicolumn{1}{||c||}{Model (\#Parameters)} & \multicolumn{3}{c||}{Fox} & \multicolumn{3}{c||}{Silatus} & \multicolumn{3}{c||}{Average} \\
\midrule
{} & Recall & Precision & F1 & Recall & Precision & F1 & Recall & Precision & F1 \\
\midrule
EasyOCR (24M) & 10.25 & 12.39 & 10.67 & 18.76 & 63.98 & 25.18 & 14.5 & 38.19 & 17.93 \\
Tesseract (unknown) & 31.51 & 35.78 & 32.64 & 20.27 & \textbf{71.53} & 26.88 & 25.89 & 53.65 & 29.76 \\
DocOwl 1.5 (8.1B) & 2.69 & 15.42 & 3.11 & 14.36 & 70.96 & 20.0 & 8.53 & 43.19 & 11.55 \\
Llama 3.2 (11B) & \textbf{73.72} & \textbf{71.46} & \textbf{68.82} & \underline{23.96} & 69.77 & \underline{27.19} & \textbf{48.84} & \textbf{70.62} & \underline{48.00} \\
Llava 1.6 (7B) & 25.84 & 13.74 & 13.97 & 19.47 & 45.03 & 20.82 & 22.65 & 29.38 & 17.39 \\
GOT (570M) & 38.98 & 49.94 & 38.49 & 19.63 & \underline{71.45} & 25.76 & 29.3 & 60.7 & 32.12 \\
Ours (77M) & \underline{67.03} & \underline{66.71} & \underline{66.74} & \textbf{26.22} & 71.43 & \textbf{32.63} & \underline{46.63} & \underline{69.07} & \textbf{49.68}  \\
\hline
\hline
\end{tabular}
}
\label{table:additive_or_filter_7}
\end{center}
\end{table*}

\begin{figure}[!htbp]
\centering
    \includegraphics[width=0.5\textwidth]{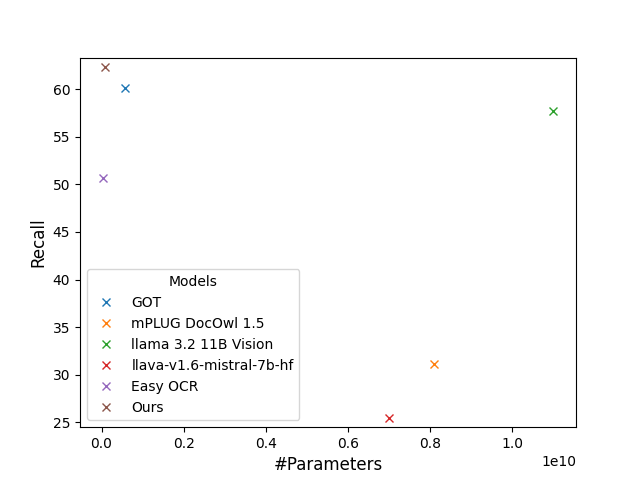}
    \caption{Average recall vs. number of parameters}
\label{fig:Average_additive_or_filter_0_recall_case_insensitive_vs_parameters}
\end{figure}

Our model is the only one to consistently achieve the best or second-best performance across all datasets and augmentation scenarios, highlighting its robustness and strong generalization capabilities—despite using a small number of parameters. Average recall on the clean datasets is shown in Fig.~\ref{fig:Average_additive_or_filter_0_recall_case_insensitive_vs_parameters} as a function of number of parameters, demonstrates the effectiveness of our method.

\section{Conclusion}
This research demonstrates the effectiveness of modular OCR systems, particularly when trained on web-scraped datasets specifically designed for modular training. Unlike LVLMs, which rely on large-scale, end-to-end training without fine-grained localization, our dataset was crafted to support modular pipelines by providing precise word-level annotations necessary for detection and recognition models. Additionally, we introduced loss masking during detection training to prevent backpropagation errors in regions with uncertain text labels. To further enhance the diversity and realism of the training data, we introduced the online augmentation technique, allowing to modify fonts, text styles, and content dynamically before capturing website screenshots. These enhancements allow modular OCR to achieve superior results, especially in noisy and resource-constrained environments. Future work in our lab will focus on developing efficient models for additional document analysis tasks, such as table detection and form understanding by extending the principles demonstrated in this work.

\end{document}